\documentclass[letterpaper, 10 pt, conference]{ieeeconf}  

\IEEEoverridecommandlockouts                              

\usepackage{amsmath} 
\usepackage{algorithm}
\usepackage{algorithmic}
\usepackage{subcaption}
\usepackage{graphicx}
\usepackage{multirow}
\usepackage{booktabs}
\usepackage{longtable}
\usepackage{bm}

\title{\LARGE \bf
How Reliable is Validation Accuracy for Estimating Surrogate Model Generalization in Surrogate-Assisted Evolutionary Algorithms?
}

\author{Yuki Hanawa$^{1}$, Tomohiro Harada$^{2}$ and Yukiya Miura$^{3}$
\thanks{*This research was supported by the Okawa Foundation for Information and Telecommunications Research Grant (Grant No.: 24-05).}
\thanks{$^{1}$Yuki Hanawa is with Graduate School of Systems Design, Tokyo Metropolitan University, Hino, Tokyo, Japan
        {\tt\small hanawa-yuki@ed.tmu.ac.jp}}%
\thanks{$^{2}$Tomohiro Harada is with Graduate School of Science and Engineering, Saitama University, Saitama, Saitama, Japan
        {\tt\small tharada@mail.saitama-u.ac.jp}}%
\thanks{$^{3}$Yukiya Miura is with Faculty of Systems Design, Tokyo Metropolitan University, Hino, Tokyo, Japan
        {\tt\small miura@tmu.ac.jp}}%
}

\begin{document}

\maketitle
\thispagestyle{empty}
\pagestyle{empty}

\begin{abstract}

Surrogate-assisted evolutionary algorithms (SAEAs) address expensive optimization problems using surrogate models to approximate costly evaluation functions. To develop effective SAEAs, evaluating the generalization performance of surrogate models during the search process is crucial. 
In practice, surrogate accuracy is typically estimated using validation accuracy computed from a holdout subset of the limited training data. This estimate is then used to guide parameter tuning or surrogate model selection. However, whether validation accuracy reliably reflects test accuracy on unseen data is unclear, especially when only a small training dataset is available in SAEAs. Despite its practical importance, the relationship between validation and test accuracies in SAEAs has not been systematically investigated.
This study examines the reliability of validation accuracy as an indicator of surrogate model generalization. Toward this goal, we implement surrogate-assisted particle swarm optimization with a generation-based strategy and employ radial basis function (RBF) models, which are commonly used in recent SAEA research. Experiments are conducted on CEC 2015 benchmark problems to analyze the relationship between validation and test accuracies. The results reveal that validation accuracy does not consistently correlate with test accuracy, suggesting that it is not a reliable indicator of surrogate model generalization in SAEAs.

\end{abstract}

\section{Introduction}
Evolutionary algorithms (EAs) are widely used optimization methods for real-world optimization problems owing to their robustness in handling complex objective landscapes and constrains~\cite{MEZURAMONTES2011173,Slowik2020}. However, when dealing with expensive optimization problems (EOPs) where evaluating a single solution requires computationally intensive simulations or complex calculations, the required runtime can become too large to be practical~\cite{EOP}.
Surrogate-assisted evolutionary algorithms (SAEAs) have been actively studied to address this challenge~\cite{HE2023119495,JIN201161,Jin2021}. SAEAs employ machine learning models, known as surrogate models, to replace expensive evaluation functions with low-cost approximation models. These surrogates enable efficient exploration of the search space within realistic computational budgets.

The prediction accuracy of surrogate models plays a central role in determining the performance of SAEAs~\cite{9240452}. Previous studies analyzed this relationship using pseudo-surrogate models with controlled accuracy, revealing that optimal surrogate management strategies depend on the model's accuracy~\cite{hanawa2025impactsurrogatemodelaccuracy, 10611759}. Accordingly, recent studies have proposed adaptive mechanisms in SAEAs that adjust parameters or switch search strategies based on surrogate accuracy~\cite{10081394,10022105,10294738}.
For such adaptive control to be effective, it is essential to evaluate surrogate accuracy accurately during optimization~\cite{Mehmani2015,BenSalem2018}.

In practice, many SAEAs evaluate surrogate accuracy using validation accuracy obtained via the holdout method, which splits the dataset into training and validation sets. This approach is standard in a general machine learning context. However, unlike typical machine learning tasks, SAEAs aim to discover promising solutions using as few actual evaluations as possible. Consequently, the dataset size for surrogate training is often limited to a few hundred to a few thousand samples at most. In such cases, the validation set becomes even smaller, raising a key research question (RQ): Can validation accuracy from such limited data reliably indicate the generalization performance of surrogate models on unseen data? If validation accuracy does not reliably reflect test accuracy, it may lead to incorrect assessments of surrogate model quality during optimization. This can cause suboptimal parameter tuning or inappropriate switching of search strategies in adaptive SAEAs and degrade overall optimization performance.

Despite the importance of this issue, no prior study has investigated the relationship between validation accuracy and test accuracy in SAEAs. This study aims to bridge this gap by examining whether validation accuracy can reliably reflect test accuracy in the SAEA context. We conduct our analysis using surrogate-assisted particle swarm optimization (SAPSO) with a generation-based strategy (GB)~\cite{JIN201161} and radial basis function (RBF) models, referred to as SAPSO-RBF. We select RBF models because they have been widely adopted in recent SAEA studies due to their effectiveness and simplicity. The algorithm is applied to the CEC 2015 benchmark problems~\cite{Chen2015ProblemDA}, and we compare validation and test accuracies to assess the validity of using validation accuracy as a surrogate measure in realistic SAEA scenarios.

\section{Baseline Algorithm}\label{baseline}
This study uses SAEA based on particle swarm optimization (PSO)~\cite{10.1162/EVCO_r_00180, 488968}. As surrogate models, we employ the radial basis function (RBF) generally used in recent SAEAs. The subsequent sections first explain PSO and then describe the RBF model. Finally, we explain the detailed procedure of surrogate-assisted PSO used in this study.

\subsection{Particle Swarm Optimization}
PSO is a metaheuristic based on swarm intelligence. Inspired by the collective behavior of bird flocks and fish schools, which share information to search for optimal positions, PSO has been widely applied to solving complex optimization problems. Each \(i\)-th particle (solution) has a position \(\bm{x}_i\) and a velocity \(\bm{v}_i\), and they are updated by the following equations:
\begin{gather}
    \bm{v}_i^{t+1} = \omega\bm{v}_i^t + c_1r_1(\bm{pbest}_i - x_i^t) + c_2r_2(\bm{gbest}- \bm{x}_i^t)\\
    \bm{x}_i^{t+1} = \bm{x}_i^t + \bm{v}_i^{t+1}
\end{gather}
where \(\bm{pbest}_i\) represents the best position found so far by each particle, while \(\bm{gbest}\) denotes the best position found by the entire swarm. The parameter \(\omega\) controls the inertia, which balances exploration and exploitation by determining how much of the previous velocity is maintained. The coefficients \(c_1\) and \(c_2\) are learning factors that control the influence of the particle's own experience and the swarm's collective experience, respectively. The variables \(r_1\) and \(r_2\) are random numbers sampled from a uniform distribution in \([0, 1]\).

The position and velocity update process is repeated iteratively until a stopping criterion is met. Due to its simplicity and effectiveness, PSO is widely used as a baseline optimizer in SAEAs.

\subsection{Surrogate Models}
In this analysis, we use the RBF model to directly predict the actual evaluation values.

RBF is an interpolation method applicable to scattered data points in arbitrary dimensions, constructing an approximate function through a linear combination of basis functions centered at observed data points. The surrogate model using RBF is expressed as follows:

\begin{equation}
    \hat{f}_{RBF}(\bm{x}) = \sum_{i=1}^N\omega_i\phi(\|\bm{x} - \bm{x}_i \|)
\end{equation}
where \(\bm{x}\) represents the input point, \(\bm{x}_i\) denotes the \(i\)-th observed data point, and \(\omega_i\) is a weight parameter to be learned. The function \(\phi\) represents a kernel function. Commonly used kernel functions include multiquadric, cubic, and Gaussian fuctions. In this analysis, we use the multiquadric function defined as follows:

\begin{gather}
    \phi(r) = \sqrt{r^2+c^2}\\
    r = \|\bm{x} - \bm{x}_i \|
\end{gather}
where \( r \) represents the Euclidean distance between data points, and \( c \) is the shape parameter. The multiquadric function has the advantage of controlling the smoothness and locality of the approximation by adjusting the value of \( c \).

To train the RBF model, we first construct the kernel matrix \( \bm{K} \) using the pairwise distances between observed data points as \( K_{ij} = \phi(\|\bm{x}_i - \bm{x}_j\|) \). Next, the weight parameters \( \boldsymbol{\omega} = [\omega_1, ...,\omega_N]^\top\) are obtained by solving the linear system \( \bm{K} \boldsymbol{\omega} = \bm{y} \), where \(\bm{y}\) indicates the vector of response values corresponding to the input data points.

\subsection{Surrogate-assisted PSO}
In recent years, the generation-based (GB) strategy has become a mainstream approach in SAEAs, as it efficiently reduces computational cost while maintaining optimization performance~\cite{JIN201161}. The GB strategy evolves the population using only a surrogate model for a predefined number of generations without relying on actual evaluation functions during this period. After completing these generations, the most promising solution in the final population is evaluated using an actual evaluation function. 
By fully utilizing surrogate models over several generations, the GB strategy minimizes the number of expensive evaluations, making it particularly suitable for problems where function evaluations are costly. Given its widespread adoption and demonstrated effectiveness, this study adopts the GB strategy.


\begin{algorithm}[tb]
    \caption{A pseudocode of SAPSO-RBF}
    \label{algorithm:SAPSORBF}
    \begin{algorithmic}[1]
        \STATE Generate the initial sample of \(5d\) solutions using Latin hypercube sampling (LHS)
        \STATE Evaluate all initial solutions and store them in an archive \(\mathcal{A}\)
        \STATE Set\:\(FE=5d\)
        \STATE Select the best \(N\) solutions from \(\mathcal{A}\) for the population \(P\)
        \WHILE{\(FE < maxFE\)}
            \STATE \(gen = 0\)
            \WHILE{\(gen < maxGen\)}
                \STATE Update velocities and positions to generate \(N\) offspring
                \FOR{\(i = 1:N\)}
                    \STATE Select \(5d\) nearest solutions from \(\mathcal{A}\) to the $i$-th offspring as dataset \(\mathcal{D}\)
                    \STATE Train a surrogate model \(\mathcal{S}\) using \(\mathcal{D}\)
                    \STATE Predict the \(i\)-th offspring evolution value using \(\mathcal{S}\)
                \ENDFOR
                \STATE Update personal best positions based on predicted values
                \STATE Update a global best position based on predicted values
                \STATE \(gen = gen + 1\)
            \ENDWHILE
            \STATE Evaluate the predicted global best solution using an actual function
            \STATE Add an actual evaluated solution to \(\mathcal{A}\)
            \STATE \(FE = FE + 1\)
            \STATE Select the best \(N\) solutions from \(\mathcal{A}\) for the next population
        \ENDWHILE
    \end{algorithmic}
\end{algorithm}

In our analysis, we implement a GB-based SAEA using PSO. We combine PSO with an RBF model as the surrogate, referred to as SAPSO-RBF.
Algorithm~\ref{algorithm:SAPSORBF} presents the pseudocode of SAPSO-RBF. In Algorithm~\ref{algorithm:SAPSORBF}, \(d\) represents the dimension of the design variables, \(N\) indicates the population size, and \(maxFE\) indicates the maximum number of evaluations. The variable \(gen\) represents the generation counter within a GB loop, and \(maxGen\) represents the number of generations to evolve the population solely using a surrogate model. 

Initially, \(5 \times d\) solutions are generated using Latin hypercube sampling (LHS), and evaluated using the actual evaluation function. Then, all evaluated solutions are stored in an archive \(\mathcal{A}\) and used for training the surrogate. During each generation (lines 7--17), the personal best and global best positions are updated based on the evaluation values predicted by the surrogate model \(\mathcal{S}\). For each offspring, a surrogate model is constructed using a dataset \(\mathcal{D}\) consisting of \(5 \times d\) nearest solutions selected from the archive \(\mathcal{A}\), and the surrogate is used to predict the evaluation value of the offspring (lines 11--12). 

After evolving the population for \(maxGen\) generations using the surrogate, the global best solution in the final generation is evaluated using the actual evaluation function (line 18), and the evaluated solution is added to the archive \(\mathcal{A}\) (line 19). For the next surrogate-assisted evolutionary phase, the top \(N\) solutions in the archive are selected as the new population (line 21). This process repeats until the maximum number of evaluations (\(maxFE\)) is reached.

\section{Evaluation Procedure of Surrogate Accuracy}\label{method}
This section describes the procedure for analyzing the reliability of the validation accuracy in estimating test accuracy during the optimization process of SAEAs. Specifically, we investigate whether the validation accuracy computed using the holdout method reliably reflects the generalization performance of the surrogate accuracy using SAPSO-RBF as the testbed. Section~\ref{1} first explains how validation and test accuracies are measured. Then, Section~\ref{2} introduces the prediction accuracy metrics used in this study. Section~\ref{3} explains the accuracy measurement procedure, and Section~\ref{4} presents how we compare validation and test accuracies using the concordance correlation coefficient (CCC).

\subsection{Validation and Test Accuracy Evaluation}\label{1}
We evaluate how well the validation accuracy evaluated using the holdout method approximates the test accuracy of the surrogate models. Specifically, the dataset is selected from the archive which are \(k\) nearest solutions to the target individual. This dataset is randomly split into training set \(\mathcal{D}_{train}\) (80\%) and validation set \(\mathcal{D}_{val}\) (20\%). The surrogate model is trained on \(\mathcal{D}_{train}\), while its validation accuracy is assessed using \(\mathcal{D}_{val}\). In Algorithm~\ref{algorithm:SAPSORBF}, the holdout method is executed in line 10 as a part of the surrogate model training process. Separately, a test dataset \(\mathcal{D}_{test}\) is randomly generated independently of the archive, and the test accuracy is computed using \(\mathcal{D}_{test}\).

\subsection{Accuracy Metrics: MAE and Rank Correlation}\label{2}
To evaluate surrogate accuracy, we use the mean absolute error (MAE) and Kendall's rank correlation coefficient ($\tau$).

The MAE quantifies prediction error of a surrogate model as the average absolute difference between true and predicted evaluation values. MAE is defined as follows:
\begin{equation}
\text{MAE} = \frac{1}{N} \sum_{i=1}^{N} \left| f_{\text{pred}}^{(i)} - f_{\text{true}}^{(i)} \right|
\end{equation}
where \( N \) is the number of data points, \( f_{\text{pred}}^{(i)} \) represents the predicted value for the \( i \)-th data, and \( f_{\text{true}}^{(i)} \) denotes the corresponding true value. A lower MAE indicates higher prediction accuracy.

Kendall's (\(\tau\)) measures the ordinal association between true and predicted rankings and is defined as follows:
\begin{equation}
\tau = \frac{P - Q}{N (N - 1)/2}
\end{equation}
where \(P\) is the number of concordant pairs, \(Q\) is the number of discordant pairs, and \(N\) is the total number of data points. The denominator, \(N(N-1)/2\), represents the total number of data pairs. Kendall's \(\tau\) ranges from $-1$ to 1, where a value close to 1 indicates strong agreement (i.e., high prediction accuracy), a value close to $-1$ indicates strong disagreement, and a value of 0 implies no correlation between the true and prediction orderings.

In SAEAs, because search strategies are often guided by the relative rankings of solutions rather than their exact evaluation values, a high $\tau$ value implies that the surrogate model can efficiently support the search process by preserving the correct order of solutions.

\subsection{Accuracy Measurement Procedure}\label{3}

\begin{algorithm}[tb]
    \caption{Accuracy measurement procedure used to compute MAE and $\tau$}
    \label{algorithm:SAPSORBFaccracy}
    \begin{algorithmic}[1]
        \STATE Generate 1000 test data \(\mathcal{D}_{test}\) within 10\% of the domain centered on the \(i\)-th offspring by LHS evaluate them with the true evaluation function
        \STATE Predict evaluations for \(\mathcal{D}_{val}\) and \(\mathcal{D}_{test}\)
        \STATE Calculate MAE for both \(\mathcal{D}_{val}\) and \(\mathcal{D}_{test}\)
        \STATE Calculate \(\tau\) for both \(\mathcal{D}_{val}\) and \(\mathcal{D}_{test}\)
    \end{algorithmic}
\end{algorithm}
Algorithm~\ref{algorithm:SAPSORBFaccracy} shows the procedure used to compute MAE and Kendall's $\tau$ for both $D_{val}$ and $D_{test}$. This procedure is executed after line 12 in Algorithm~\ref{algorithm:SAPSORBF}.
First, 1000 test data points \(D_{test}\) are generated within a local region (10\% of the domain) centered around the target offspring using LHS, and their true evaluation values are computed (line 1). Next, the evaluation values for both \(\mathcal{D}_{val}\) and \(\mathcal{D}_{test}\) are predicted using the trained surrogate model (line 2). Then, MAE and Kendall's $\tau$ are computed for both datasets (lines 3 and 4).

\subsection{Comparison of Validation and Test Accuracies}\label{4}

To evaluate the reliability of the validation accuracy as an estimator of test accuracy, we use the concordance correlation coefficient (CCC) \cite{Lin1989}. While Pearson's correlation coefficient is commonly used to assess the linear relationship between two variables, CCC is preferred in this study because it considers both correlation and mean bias between the measurements. CCC denoted as \( \rho_c \) is defined as follows:
\begin{equation}
    \rho_c = \frac{2 \rho \sigma_X \sigma_Y}{\sigma_X^2 + \sigma_Y^2 + (\mu_X - \mu_Y)^2}
\end{equation}
where \( \rho \) is Pearson's correlation coefficient, $\mu_X$ and $\mu_Y$ represent their means, and \( \sigma_X^2 \) and \( \sigma_Y^2 \) are the variances of the respective measurements.  
A value of \( \rho_c = 1 \) indicates perfect positive agreement, \( \rho_c = -1 \) indicates perfect disagreement, and \( \rho_c = 0 \) implies no agreement. In general, a higher \( \rho_c \) implies stronger agreement between the two measurements.

In this study, CCC is computed between the validation and test accuracies for both MAE and Kendall's \(\tau\). If a strong correlation between the validation and test accuracies is found, the validation accuracy can be considered a reliable proxy for the test accuracy. Otherwise, reliance on validation accuracy may lead to incorrect assumption about the generalization performance of surrogate models.

\section{Experiment}
This section outlines the benchmark problems used, the parameter settings for the optimization algorithm, and the configuration of the surrogate model.
\subsection{Test Problems}
This experiment uses three benchmark functions from the CEC2015 competition \cite{Chen2015ProblemDA}, \(f1\), \(f4\) and \(f13\). 
The functions \(f1\) is unimodal, \(f4\) is multimodal, and \(f13\) combines characteristics of both unimodal and multimodal landscapes. The dimensionality of the design variables is set to 10.

\subsection{Parameter Settings}
The population size is set to 40. The coefficients \(c_1\) and \(c_2\) are both set to 1.4955. The inertia weight \(\omega\) is defined as \(\omega = 0.5 + (1.0 - 0.5) \times rand\), where \(rand\) is a uniformly distributed random number uniformly sampled from the range of \([0,1]\).
The maximum number of function evaluations \(maxFE\) is set to 1200. The maximum generation of surrogate evolution \(maxGen\) is set to 30. For the RBF surrogate model, we employ the multiquadric kernel with the shape parameter \(c\) is set to 2.0. We conduct 10 independent trials for each problem.

\section{Result and Discussion}

Figs.~\ref{fig:rbf-mae} and \ref{fig:rbf-rank} show the transitions of MAE and Kendall's \(\tau\), respectively. In these figures, the horizontal axis represents the number of actual function evaluations, while the vertical axis indicates MAE and \(\tau\). Blue points indicate the validation accuracy, while red ones indicate the test accuracy.

In Algorithm~\ref{algorithm:SAPSORBF}, a surrogate is created for each individual in the population every generation. Thus, since a total of \(N=40\) surrogate models are trained for each generation, 40 accuracies are calculated for each generation, and we compute their average. Note that the number of generations of the surrogate evolution is \(maxGen = 30\), but displaying all of them makes the figures overly complicated. Hence, only the results at the 30th generation are displayed. Additionally, since the first 50 actual evaluations correspond to the initial solution generation phase, they are not displayed in the figures.

\subsection{Prediction Accuracy}
\subsubsection{MAE}

\begin{figure*}[tb] 
  \centering
  \begin{subfigure}{0.32\linewidth}
      \includegraphics[width=\linewidth]{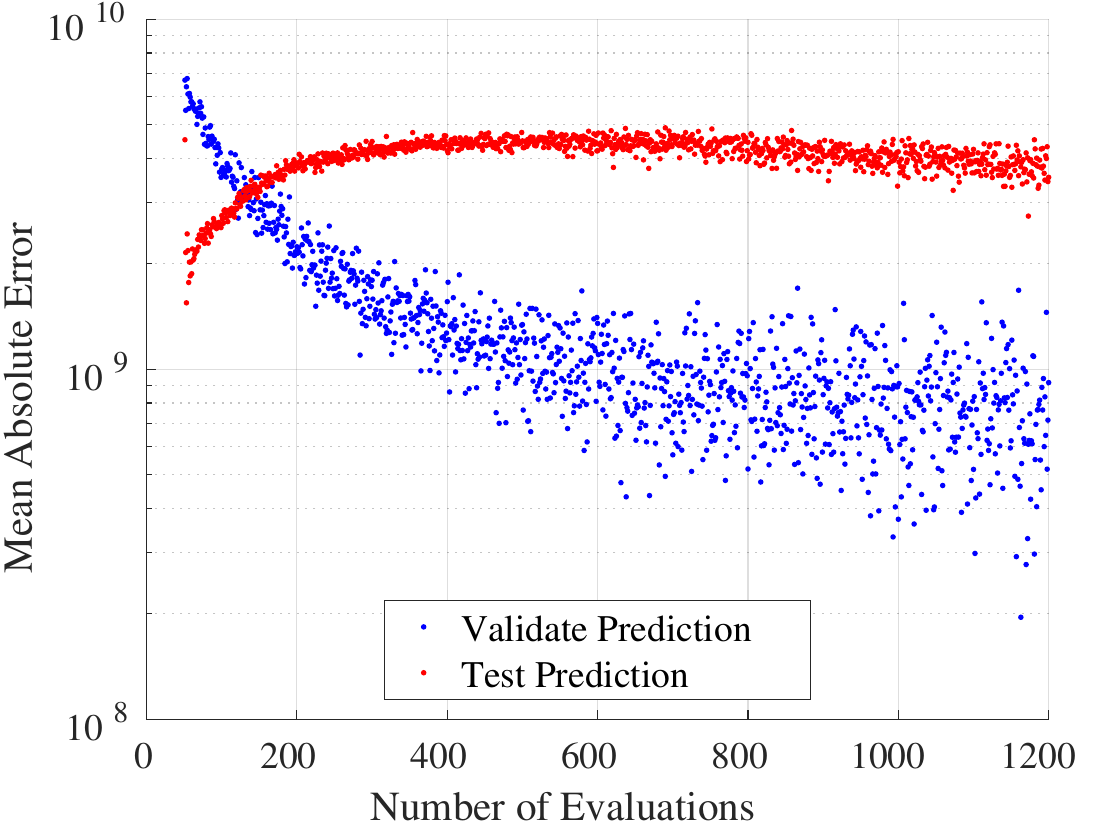}
      \caption{\(f1\)}
      \label{fig:predict_run1_f1_gen30}
  \end{subfigure}
  \hfill
  \begin{subfigure}{0.32\linewidth}
      \includegraphics[width=\linewidth]{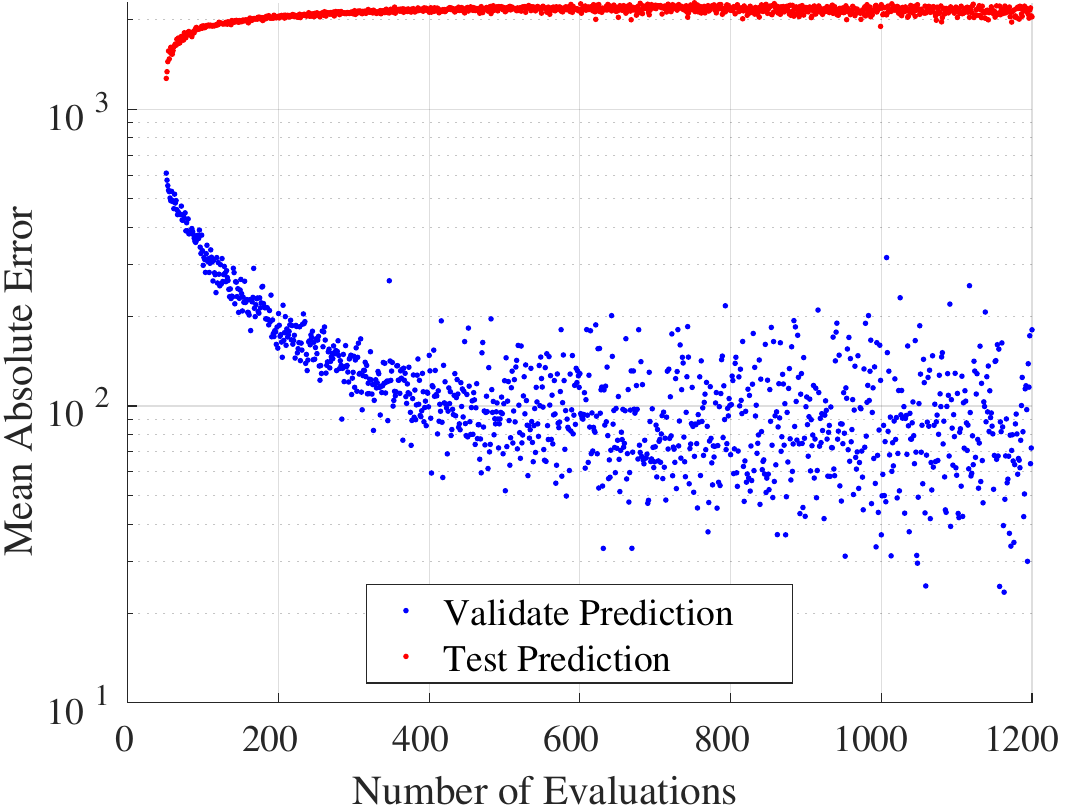}
      \caption{\(f4\)}
      \label{fig:predict_run1_f4_gen30}
  \end{subfigure}
  \hfill
  \begin{subfigure}{0.32\linewidth}
      \includegraphics[width=\linewidth]{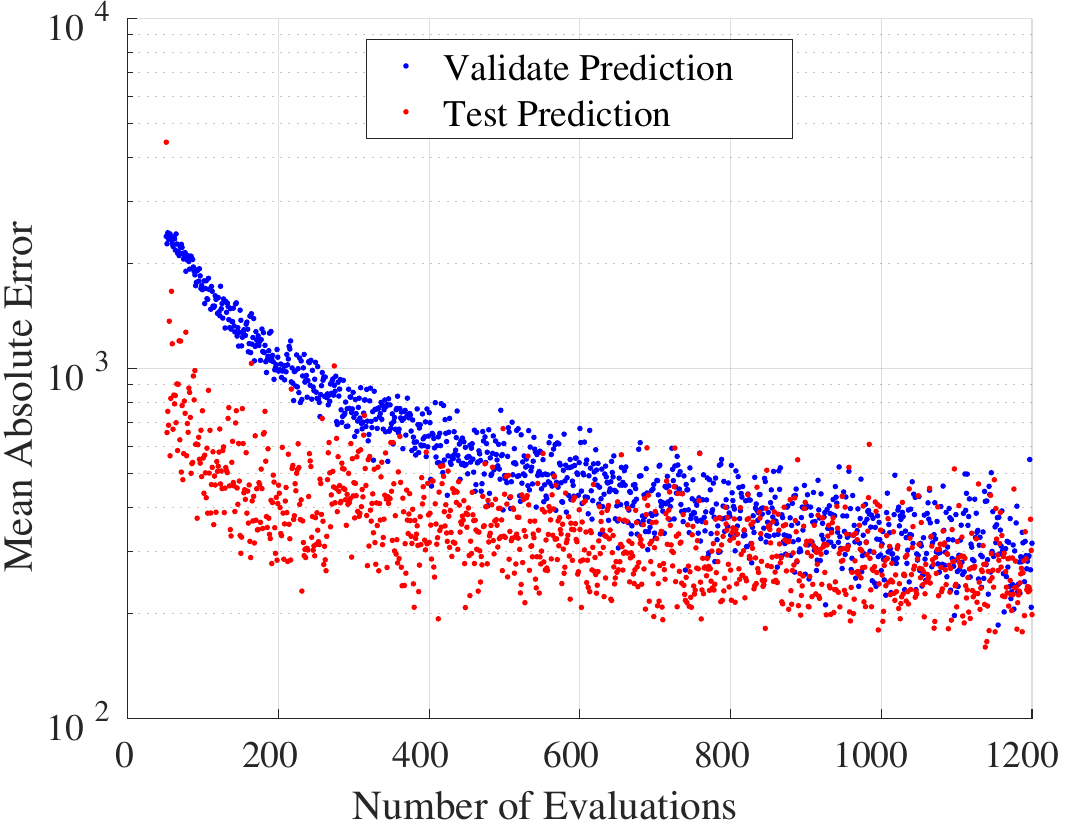}
      \caption{\(f13\)}
      \label{fig:predict_run1_f13_gen30}
  \end{subfigure}
  \caption{The transition of MAE for the validation/test data when using SAPSO-RBF (lower is better)}
  \label{fig:rbf-mae}
\end{figure*}

Fig.~\ref{fig:predict_run1_f1_gen30} shows the MAE transition for the unimodal function \(f1\). The validation MAE is initially high but gradually decreases after approximately 150 evaluations. In contrast, the test MAE starts at a relatively low value but increases and stabilizes at a high error. While the two MAEs overlap around 150 evaluations, they diverge significantly afterward, with the test MAE remaining higher.

Fig.~\ref{fig:predict_run1_f4_gen30} shows the result for the multimodal function \(f4\), showing a similar trend to $f1$. The validation MAE decreases as the number of actual evaluations increases, while the test MAE increases and stabilizes at a high value. Throughout the process, the test MAE consistently exceeds the validation MAE.

Fig.~\ref{fig:predict_run1_f13_gen30} shows the result for the composite function \(f13\). As with the other two functions, the validation MAE improves as the number of actual evaluations increases. On the other hand, unlike the other functions, the test MAE also decreases as the number of evaluations increases and remains lower than the validation MAE.

This result is attributed to the training strategy used in SAPSO. The surrogate model is trained using solutions in the archive that are neighbors of the target solution, which leads to overfitting. The archive accumulates more solutions as the search progress, the local density around the search points increases. This causes the surrogate model to become biased toward highly localized training data. Consequently, although the surrogate model shows high validation accuracy, its performance on the test data uniformly sampled from a broader range tends to deteriorate due to limited generalization.

\subsubsection{Rank Correlation}

\begin{figure*}[tb] 
  \centering
  \begin{subfigure}{0.32\linewidth}
      \includegraphics[width=\linewidth]{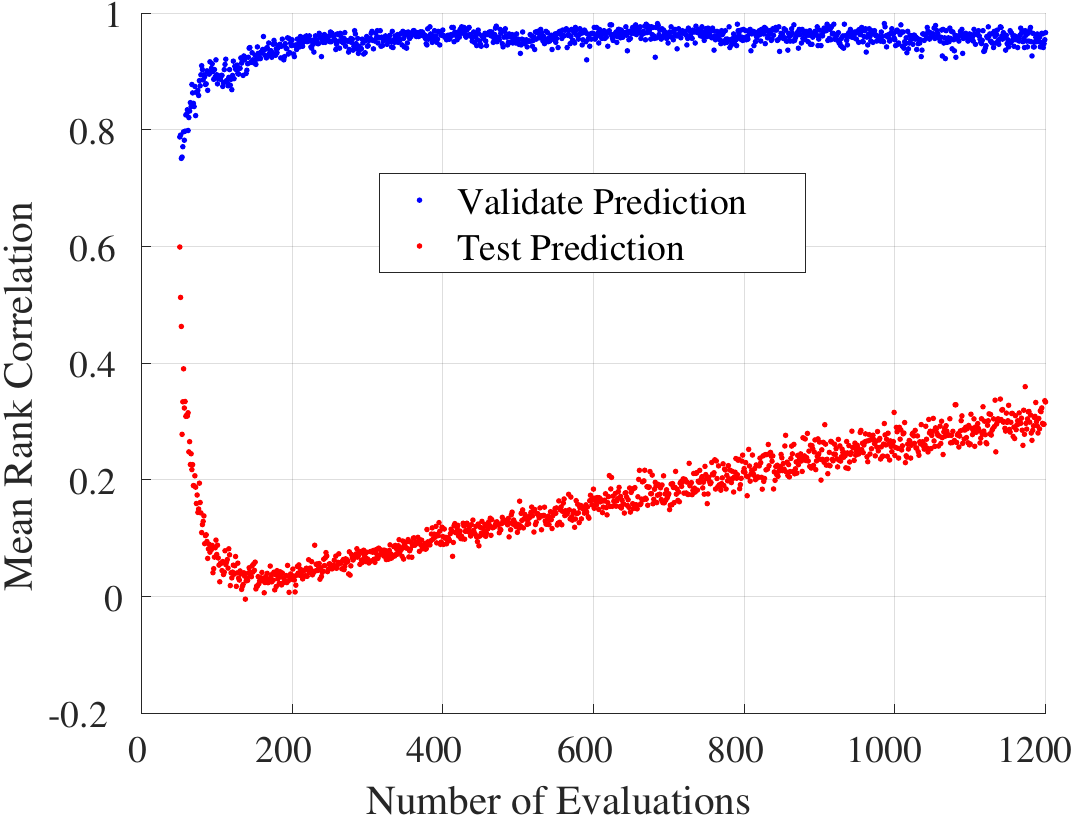}
      \caption{\(f1\)}
      \label{fig:rank_run1_f1_gen30}
  \end{subfigure}
  \hfill
  \begin{subfigure}{0.32\linewidth}
      \includegraphics[width=\linewidth]{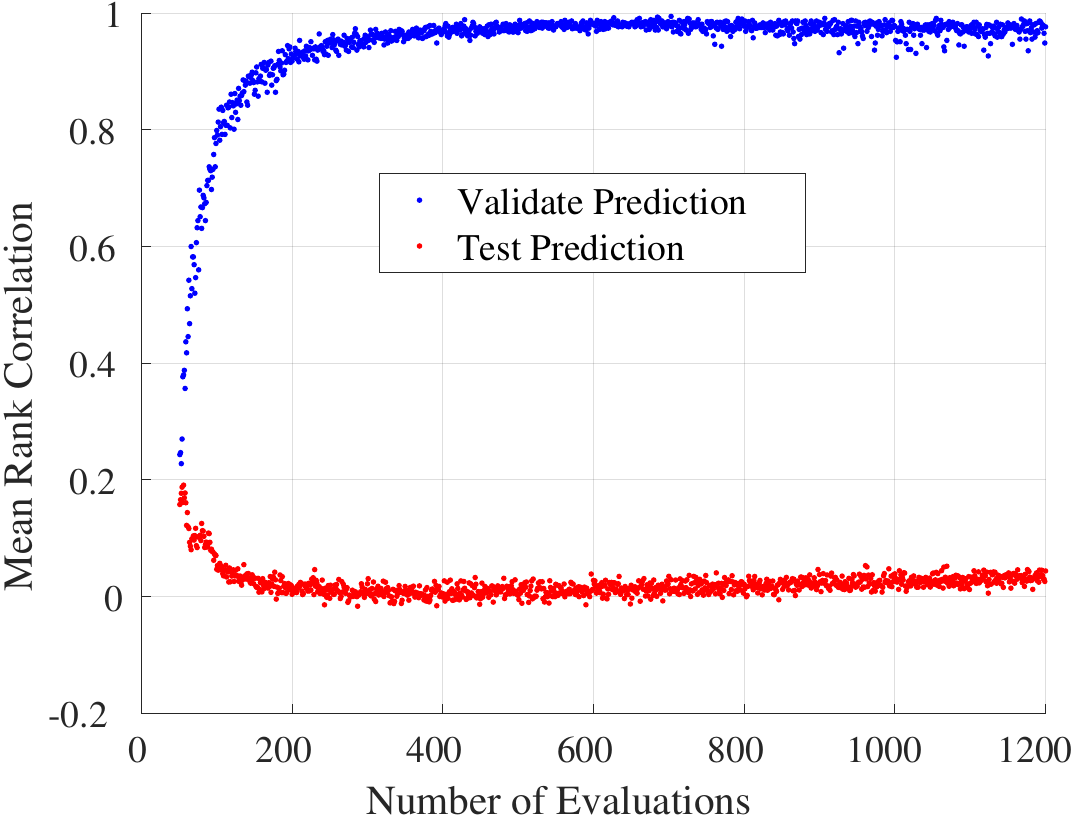}
      \caption{\(f4\)}
      \label{fig:rank_run1_f4_gen30}
  \end{subfigure}
  \hfill
  \begin{subfigure}{0.32\linewidth}
      \includegraphics[width=\linewidth]{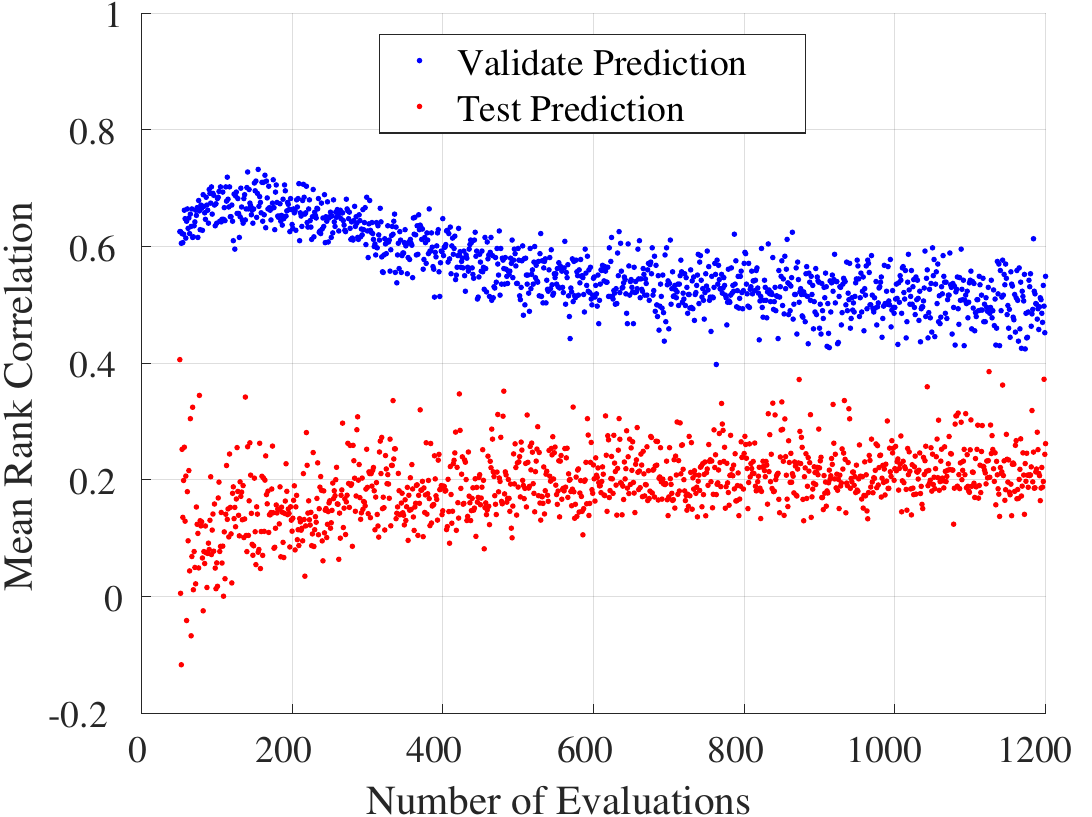}
      \caption{\(f13\)}
      \label{fig:rank_run1_f13_gen30}
  \end{subfigure}
  \caption{The transition of Kendall's \(\tau\) for the validation/test data when using SAPSO-RBF (higher is better)}
  \label{fig:rbf-rank}
\end{figure*}

For \(f1\), Fig.~\ref{fig:rank_run1_f1_gen30} shows that the validation Kendall's \(\tau\) is close to 1, indicating that the ranking order between the true and predicted evaluation values is nearly identical on the validation data. In contrast, the test Kendall's $\tau$ stays around 0.2, though it slightly improves as the number of actual evaluations increases. Notably, at approximately 150 evaluations, the test Kendall's \(\tau\) approaches near zero. This result indicates that the RBF model fails to predict the ranking order of unseen solutions accurately.

Fig.~\ref{fig:rank_run1_f4_gen30} shows a similar trend for \(f4\). The validation Kendall's \(\tau\) stays close to 1 after 150 evaluations, while the test Kendall's $\tau$ remains near zero. 
This means that, in both \(f1\) and \(f4\), the increase in the test MAE is not simply due to a uniform offset in the predicted values but rather because the surrogate model fails to capture the landscape, including the relative ordering of evaluation values.

From Fig.~\ref{fig:rank_run1_f13_gen30}, for \(f13\), the validation Kendall's \(\tau\) ranges between approximately 0.5 to 0.7, while the test $\tau$ varies between 0 to 0.3 for test data. 
Although both exhibit a positive correlation, the ranking performance on test data is inferior to that on validation data. Despite the relatively low MAE observed for \(f13\), Kendall's \(\tau\) does not consistently show high values. This indicates that although RBF achieves a small MAE, it fails to preserve the correct ranking of solutions.

Across all functions, validation Kendall's \(\tau\) consistently exceeds test Kendall's \(\tau\), highlighting a fundamental limitation of the RBF surrogate in generalizing ranking relationships to unseen solutions.

\subsection{Correlation between Validation and Test Accuracies}
\begin{table}[tb]
\centering
\caption{CCC of MAE and Kendall's \(\tau\) for validation and test data
\label{ccl}
}
\scalebox{1}{
\begin{tabular}{lrrrrrr} 
\toprule
   & \multicolumn{3}{c}{MAE} & \multicolumn{3}{c}{Kendall's \(\tau\)}\\
   \cmidrule(lr){2-4} \cmidrule(lr){5-7}
   & Ave. & Min. & Max.& Ave. & Min. & Max.\\ 
\midrule
\(f1\)  & \(-0.04\) & \(-0.07\) & 0.03 &  0.02  & \(-0.00\) & 0.04\\ 
\(f4\)  &  0.19 & \(-0.03\) & 1.00&  0.01  & \(-0.01\) & 0.09\\ 
\(f13\) &  0.43 &  0.30 & 0.54 &  0.05  &  0.03 & 0.08\\ 
\bottomrule
\end{tabular}
}
\end{table}
Table~\ref{ccl} summarizes CCC between the validation and test accuracies for MAE and Kendall's \(\tau\) over 10 trials. 

\subsubsection{MAE}
For \(f1\), the CCC values are consistently below 0.07 in absolute magnitude, indicating no correlation between the validation and test MAE. 
For \(f4\), most trials show no correlation; however, two out of ten trials, exhibit CCC values exceeding 0.7, showing a strong positive correlation. Upon closer examination, this is attributed to a few outlier values that excessively affected the calculation of CCC.
In fact, when these outlier values are excluded, the average, minimum, and maximum of CCC values of MAE for \(f4\) respectively become \(-0.01\), \(-0.04\), and 0.00, respectively.
Thus, even for \(f4\), there is no correlation between the validation and test MAE.
For \(f13\), the CCC values range between 0.3 and 0.55, indicating a weak positive correlation. 

These findings suggest that, in unimodal and multimodal functions, the validation MAE does not correlate with the test MAE, making it difficult to estimate the generalization performance using the holdout method.

In contrast, for composite functions, the CCC values exhibit relatively higher compared to the other functions.
This feature can be attributed to the lower bias in the archive data distribution. To further investigate this hypothesis, we computed the mean of the average k-nearest neighbor (k-NN) densities across 10 trials for each archive (with \(k=50\)). These values are defined as follows:
\begin{equation}
    \bar{D} = \frac{1}{n} \sum_{i=1}^{n}\frac{1}{\frac{1}{k} \sum_{j=1}^{k} d(x_i, x_j)} 
\end{equation}
where \(d(x_i,x_j)\) denotes the Euclidean distance between a solution \(x_i\) and its \(k\) nearest neighbors, and \(n\) denotes the number of trials (\(n=10\)).
Higher values indicate higher archive density.
The computed densities are 0.0039 for \(f1\), 0.0050 for \(f4\), and 0.0027 for \(f13\). These results indicate that the archive in \(f13\) is relatively sparse, reducing the risk of overfitting. Consequently, the test MAE in \(f13\) correlates more closely with the validation MAE.

\subsubsection{Kendall's \(\tau\)}
The CCC values for Kendall's \(\tau\) are close to zero for all functions, indicating no correlation between the validation and test accuracies. Notably, although \(f13\) shows slightly higher MAE correlation than the other two problems, its Kendall's \(\tau\) for \(f13\) still exhibits lower, similar to $f1$ and $f4$.

\subsubsection{Summary}
Overall, both MAE and Kendall's \(\tau\) fail to show consistent correlation between validation and test accuracies in SAPSO-RBF. These results suggest that validation accuracy computed from limited training data via the holdout method is not a reliable indicator to estimate generalization performance of the RBF surrogate.

\section{Conclusion}
This study investigated the reliability of validation accuracy as an indicator of test accuracy for surrogate models in SAEAs. To this end, we implemented SAPSO with a generation-based strategy and employed an RBF model as the surrogate. 

Experiments were conducted on three CEC2015 benchmark problems (unimodal, multimodal, and composite functions) in a 10-dimensional decision space. During the optimization process, surrogate performance was evaluated using both holdout-based validation data and independently generated test data. MAE and Kendall's $\tau$ were used as evaluation metrics, and CCC was computed to quantify the agreement between the validation and test accuracies.

The experimental results showed that, for unimodal and multimodal functions, the validation MAE improved as the number of evaluations increased, whereas test MAE remained consistently high. In contrast, both validation and test MAE improved for composite functions. Kendall's $\tau$ showed high rank correlation on validation data for unimodal and multimodal functions but failed to generalize to the test data. For the composite function, the difference between validation and test $\tau$ became small as the search progressed, although test $\tau$ still remained relatively low.
CCC-based comparisons revealed no correlation between validation and test MAE for unimodal and multimodal functions and only a weak positive correlation (approximately 0.3--0.5) for the composite functions. For Kendall's $\tau$, CCC consistently showed no correlation across all function types.

These findings suggest that validation accuracy obtained through the holdout method is not a reliable proxy for test accuracy, especially under limited data conditions. To improve surrogate model reliability, future work should explore alternative accuracy estimation techniques beyond holdout validation and extend the analysis to a broader set of benchmark problems and surrogate models.

\addtolength{\textheight}{-12cm}   









\bibliographystyle{IEEEtran}
\bibliography{bibtex/bib/IEEEabrv,bibtex/bib/chde,bibtex/bib/citation,bibtex/bib/de,bibtex/bib/citation-347650551,bibtex/bib/constraint-handling_in_nature-inspired_numerical_optimization,bibtex/bib/IEEE-Xplore-Citation,bibtex/bib/name,bibtex/bib/recent-advances-in-surrogate-based-optimization,bibtex/bib/surrogate_models_in_evolutionary_single_objective_optimization,bibtex/bib/Surrogate-assisted_evolutionary_computation,bibtex/bib/jin2005,bibtex/bib/generation_pso,bibtex/bib/S0020025520311609,bibtex/bib/S0020025524001592,bibtex/bib/references}

\end{document}